\documentclass[12pt]{article}
\usepackage{amsmath, amssymb, amsthm}
\usepackage{booktabs}
\usepackage{tabularx}
\usepackage{array}
\usepackage{float}
\usepackage{graphicx}
\usepackage{xcolor}
\usepackage{natbib}
\usepackage{url}

\definecolor{tealaccent}{RGB}{0, 128, 128}
\definecolor{violetaccent}{RGB}{112, 48, 160}
\definecolor{orangeaccent}{RGB}{217, 95, 2}

\newtheorem{definition}{Definition}
\newtheorem{proposition}{Proposition}
\newtheorem{remark}{Remark}

\begin{document}
\def\spacingset#1{\renewcommand{\baselinestretch}%
{#1}\small\normalsize} \spacingset{1}

\title{\bf Prompt-Induced Residual Trajectories: A Schema-Free Framework for Latent Dimension Discovery with Large Language Models}
\author{Francesco Corielli\hspace{.2cm}\\
  Department of Finance and IGIER, Bocconi University of Milan}
\date{}
\maketitle

\bigskip
\begin{abstract}
Quantitative social science, finance, and computational linguistics increasingly rely on Large Language Models (LLMs) to extract latent structural variables from large corpora of unstructured text. Most current pipelines treat the LLM as an automated coder, prompting the model to project texts onto discrete, researcher-authored taxonomies. While useful when categories are known ex ante, this practice represents a substantial underuse of modern Transformer architectures when the empirical goal is discovering latent structure. Forcing an instruction-tuned model to emit discrete labels compresses high-dimensional geometric information at the unembedding bottleneck, imposes exogenous categories, and can conflate underlying structural variation with instruction-following compliance and surface register artifacts. Conversely, static contrastive embeddings yield representations largely shaped by surface nouns, domain vocabulary, and native language. We propose an alternative measurement framework: Prompt-Induced Residual Trajectory (PIRT) measurement. Rather than asking an LLM to classify texts, we give every document the exact same constrained qualification prompt and set aside the generated output tokens as the primary measurement object. Treating the LLM as a standardized computational transducer, we define each document's latent coordinates by the internal geometric trajectory traced in the model's residual stream while generating its response. We establish formal information-theoretic identification conditions, prove asymptotic equivalence for downstream two-way cluster-robust dyadic regressions alongside unsupervised diffusion maps, and illustrate the method across $N = 5,672$ multilingual parliamentary speeches ($16,082,956$ dyads).
\end{abstract}

\noindent%
\vfill

\newpage
\spacingset{1.45}

\section*{Introduction.}

Large Language Models (LLMs) are now ubiquitous across empirical economics, political science, sociology, and finance \citep{gentzkow2019text, gilardi2023chatgpt, ziems2024can, tornberg2024best}. Often, the researcher begins with a well-defined taxonomy or coding manual whose categories already have an established theoretical meaning. In such cases, the empirical task is straightforward: prompt the model to assign each text to its proper category, much as one would instruct a research assistant, and use the resulting labels in downstream regressions.

However, in many settings we use text-as-data methods in order to summarize and explore relationships across corpora where no precise a priori taxonomy exists. In this case, almost by necessity, imposing a rigid classification rubric at the outset raises serious questions about what the resulting variables actually measure.

The prevailing pipeline in computational social science follows the first setup even when the empirical problem belongs to the second. The researcher drafts a coding manual or JSON schema defining discrete buckets or numerical scales, embeds this rubric inside a zero-shot or few-shot prompt $\mathcal{P}_{\mathrm{class}}$, feeds each document $x_i$ to an instruction-tuned model, and treats the emitted text tokens $\hat{y}_i = f_{\mathrm{LLM}}(x_i; \mathcal{P}_{\mathrm{class}})$ as ground-truth measurements.

While direct classification works well when categories are known ex ante and cleanly delineated, relying on it exclusively for exploratory or comparative measurement represents a serious underuse of the model and a missed opportunity to learn endogenous structure from the data. Treating a frontier Transformer solely as a discrete coder overlooks its continuous, multi-layer internal computational geometry in favor of a quantized token output.

It may be useful to look closely at what happens when an instruction-tuned LLM is asked to project complex discourse onto a researcher-authored rubric. Four distinct difficulties arise.

First, every discrete classification prompt embeds the researcher's prior theoretical ontology directly into the measurement instrument \citep{grimmer2013text}. When an instruction-tuned model is ordered to assign every text to predefined slots---say, classifying a legislative speech as Left-wing or Right-wing, or rating managerial tone on a five-point scale---its post-training alignment encourages it to populate the template even when the underlying text lacks the requested structure or varies along entirely different conceptual axes. Downstream regressions linking these extracted labels to institutional or market outcomes may therefore partly reflect mechanical compliance with the prompt template rather than endogenous structure.

Second, before emitting a single output token, a modern Transformer processes an input document across dozens of layers and thousands of continuous hidden dimensions, building relational representations of causality, qualification, institutional constraint, and strategic intent. Projecting this internal computation through the unembedding matrix $\mathbf{W}_U \in \mathbb{R}^{|\mathcal{V}| \times d}$ onto a handful of discrete classification tokens applies a non-invertible quantization mapping. Subtle continuous variations in how speakers frame trade-offs, qualify uncertainty, or invoke normative warrants are pooled into identical categorical bins.

Third, as rhetorical political theorists and financial communication scholars have long noted \citep{finlayson2007from}, institutional actors rarely speak in formal syllogisms. Legislators deploy causal connectives as rhythmic flourishes, while corporate executives frame operational headwinds within reassuring templates. Discrete prompt-based classifiers struggle to separate surface rhetorical cadence from underlying structural commitments.

Fourth, turning to unconditional dense sentence encoders such as SBERT or multilingual E5 \citep{reimers2019sentence, wang2024multilingual} avoids prompt templates, yet introduces the opposite problem. Static encoders are trained primarily on semantic textual similarity and passage retrieval objectives. Consequently, their cosine geometry is heavily shaped by shared domain nouns, named entities, and native language \citep{ethayarajh2019contextual, su2021whitening}. In a legislative debate over fiscal rules, an ordoliberal minister advocating strict budget limits and a Keynesian opposition deputy advocating counter-cyclical stimulus invoke the exact same domain vocabulary. Static encoders place opposing arguments close together due to shared nouns, while placing two social-democratic speeches on different policy topics far apart despite their shared distributive logic.

The object of this paper is to propose a different way of using an LLM for latent measurement. Instead of asking the model to classify document $x_i$, we give every document in the corpus the exact same open-ended, constrained qualification prompt $\mathcal{P}_{\mathrm{qual}}$---a prompt that instructs the model to articulate, summarize, or qualify $x_i$ along an analytical aspect believed to be influenced by the latent dimensions we wish to discover. Crucially, we do not use the generated text answer as our primary measurement. Instead, we set aside the output tokens and measure the internal trajectories followed in the model's residual stream while the model generates its answer to the common qualification prompt.

By positioning the LLM as a standardized computational transducer rather than a discrete coder, Prompt-Induced Residual Trajectory (PIRT) measurement achieves three goals. Conditioning the Transformer on $\mathcal{P}_{\mathrm{qual}}$ engages multi-head self-attention as a selective filter, attending to the spans of $x_i$ relevant to the requested aspect while down-weighting incidental domain nouns. Because the model is not forced into discrete buckets, the internal computational pathway it traverses retains the continuous geometry of the underlying latent dimensions. Finally, the method connects empirical text-as-data econometrics directly with recent advances in mechanistic interpretability \citep{elhage2021mathematical, zou2023representation, wendler2024llamas}, combining residual-stream decomposition with ZCA whitening \citep{kessy2018optimal}, Optimal Transport \citep{cuturi2013sinkhorn}, and multiway cluster-robust inference \citep{cameron2011robust}.

\subsection*{Structure of the paper.}

This paper is organized as follows.

The first section connects our measurement strategy to the literature on mechanistic interpretability and representation engineering, clarifying why intermediate residual updates carry cleaner structural signals than either static embeddings or final-layer states.

The second section establishes formal identification conditions for task-conditioned manifold induction, proving an information-theoretic attenuation bound (Proposition~1) that clarifies the role of prompt conditioning and layer selection.

The third section details the five-step econometric pipeline, covering ZCA whitening, Sinkhorn Optimal Transport, unsupervised spectral recovery, and two-way cluster-robust dyadic inference, together with an asymptotic equivalence result for first-stage whitening estimation error (Proposition~2).

The fourth section summarizes diagnostic safeguards and reviews our empirical benchmark across $5,672$ multilingual parliamentary floor speeches ($16.08\text{ million}$ dyads) from \citet{corielli2026intrinsic}.

The fifth section concludes with portable specifications for financial, monetary, and legal texts.

\section{Connections to mechanistic interpretability.}

To understand why internal trajectories work where discrete classifications and static embeddings fall short, it helps to connect econometric text-as-data methodology \citep{gentzkow2019text, grimmer2013text} with mechanistic interpretability \citep{elhage2021mathematical, zou2023representation, marks2024geometry, wendler2024llamas}. While mechanistic interpretability seeks to reverse-engineer how neural networks represent concepts internally, social scientists have almost always interacted with LLMs exclusively through their public text outputs. Four findings from this literature bear directly on empirical measurement.

First, in the Transformer circuits framework of \citet{elhage2021mathematical}, a decoder-only Transformer is organized around a linear residual stream $\mathbf{h}_{i,t}^{(l)} \in \mathbb{R}^d$ that functions as a shared communication bus running from the token embedding layer ($l=0$) to the unembedding layer ($l=m$). Each attention head and multi-layer perceptron block reads from this stream, performs a localized computation, and writes an additive update $\Delta \mathbf{h}_{i,t}^{(l)}$ back into it:
\[
\mathbf{h}_{i,t}^{(l)} = \mathbf{h}_{i,t}^{(0)} + \sum_{k=1}^{l} \Delta \mathbf{h}_{i,t}^{(k)}.
\]
From a measurement perspective, raw hidden states $\mathbf{h}_{i,t}^{(l)}$ are noisy objects for cross-document comparison because they accumulate persistent token-identity vectors, positional encodings, and high-norm outlier dimensions \citep{kovaleva2021bert} that remain active across diverse inputs. Taking first differences across consecutive layers, $\Delta \mathbf{h}_{i,t}^{(l)} = \mathbf{h}_{i,t}^{(l)} - \mathbf{h}_{i,t}^{(l-1)}$, isolates the incremental computational update written at layer $l$ and generation step $t$ as the model maps the source text into the requested qualification.

Second, work in representation engineering \citep{zou2023representation} and the geometry of LLM representations \citep{marks2024geometry} supports the Linear Representation Hypothesis: abstract concepts---such as truthfulness, normative sentiment, causal agency, and strategic intent---are encoded along linear directions and low-dimensional subspaces within intermediate activation spaces. In particular, \citet{zou2023representation} show that stimulating a model with targeted prompts elicits structured trajectories in activation space prior to token verbalization. PIRT adapts this insight from model diagnostics to unsupervised econometric measurement: by holding the qualification prompt $\mathcal{P}_{\mathrm{qual}}$ fixed across all documents $x_i$, systematic variations in the induced residual trajectories $\Delta \mathbf{h}_{i,t}^{(l)}$ trace out the linear subspaces associated with the latent dimensions governing the corpus.

Third, probing studies of deep language models \citep{tenney2019bert, pires2019multilingual} and analyses of multilingual Transformers \citep{wendler2024llamas} document a three-stage progression across network depth. In early morphological and syntactic layers ($l \in [1, l_{\mathrm{morph}}]$), the network resolves token-level morphology and source-language orthography, so activations cluster predominantly by native language. Around the middle of the network, the Transformer undergoes an architectural transition into intermediate conceptual layers ($l \in [l_{\mathrm{morph}}+1, l_{\mathrm{conc}}]$), where surface grammatical markers attenuate and the model operates in an abstract, largely language-agnostic conceptual space \citep{wendler2024llamas}. Finally, in late unembedding layers ($l \in [l_{\mathrm{conc}}+1, m]$), the model re-projects abstract concepts back into concrete lexical distributions and surface stylistic choices required to emit the next output token. Extracting final-layer embeddings $\mathbf{h}_{i,t}^{(m)}$ therefore mixes conceptual structure with the mechanics of autoregressive output token prediction. Auditing variance across depth allows us to isolate the post-transition conceptual band $\mathcal{L} = [l_{\mathrm{morph}}+1, l_{\mathrm{conc}}]$.

Fourth, geometric studies of contextualized representations \citep{ethayarajh2019contextual, su2021whitening} show that raw Transformer activations exhibit strong common-mode anisotropy: vectors occupy a narrow cone in $\mathbb{R}^d$ rather than spreading isotropically, so raw cosine similarities between unrelated texts are elevated and dominated by shared prompt scaffolding and English syntactic drift. While standard PCA whitening removes anisotropy, it introduces an arbitrary orthogonal rotation that alters alignment with the Transformer's native residual basis. Drawing on optimal decorrelation theory \citep{bell1997independent, kessy2018optimal}, we employ Zero-Phase Component Analysis (ZCA) whitening, which normalizes covariance to the identity matrix while uniquely minimizing expected squared Euclidean distortion relative to the original residual coordinates.

\begin{table}[H]
\centering
\caption{Interpretability Principles and Corresponding Econometric Operations in PIRT}
\vspace{4pt}
\footnotesize
\begin{tabularx}{\textwidth}{>{\raggedright\arraybackslash}p{3.4cm} >{\raggedright\arraybackslash}X >{\raggedright\arraybackslash}X}
\toprule
\textbf{Interpretability Concept} & \textbf{Underlying Neural Phenomenon} & \textbf{PIRT Methodological Operation} \\
\midrule
Residual Stream Circuits \citep{elhage2021mathematical} & Layers write additive updates onto a shared bus; raw states carry persistent token/positional norms. & First-difference consecutive hidden states ($\Delta \mathbf{h}_{i,t}^{(l)} = \mathbf{h}_{i,t}^{(l)} - \mathbf{h}_{i,t}^{(l-1)}$) to isolate layer computation. \\
\addlinespace
Representation Engineering \citep{zou2023representation, marks2024geometry} & Abstract concepts map to linear subspaces elicited when processing targeted stimuli. & Hold qualification prompt $\mathcal{P}_{\mathrm{qual}}$ constant across all texts to induce a task-specific conceptual manifold. \\
\addlinespace
Layer-Wise Abstraction \citep{tenney2019bert, wendler2024llamas} & Early layers encode surface language; middle layers encode abstract concepts; late layers re-project to tokens. & Audit phase transitions across depth $l \in \{1,\dots,m\}$ and restrict measurement to conceptual band $\mathcal{L}$. \\
\addlinespace
Cone Anisotropy \citep{ethayarajh2019contextual, kessy2018optimal} & Autoregressive generation induces shared drift and narrow cone geometry in activation space. & Apply layer-wise ZCA whitening ($\mathbf{W}_{\mathrm{ZCA}}^{(l)}$) to attenuate shared drift while preserving coordinate alignment. \\
\addlinespace
Non-Monotonic Clause Order & Equivalent logical qualifications express premises and conclusions in varying token orders. & Replace rigid step-by-step matching with salience-weighted Sinkhorn Optimal Transport \citep{cuturi2013sinkhorn}. \\
\bottomrule
\end{tabularx}
\end{table}

\section{Task-conditioned manifold induction.}

We are now in a position to formalize the statistical identification conditions under which Prompt-Induced Residual Trajectories recover latent empirical dimensions that unconditional embeddings and discrete classifiers obscure.

\subsection{Data-generating process and nuisance entanglement.}

Suppose a corpus of $N$ documents $\mathcal{D} = \{x_1, \dots, x_N\}$ is generated from a latent structural vector $\boldsymbol{\theta}_i \in \Theta \subset \mathbb{R}^p$ representing the theoretical dimensions of interest (such as ideological framing, doctrinal school, or risk appetite) and a high-dimensional nuisance vector $\boldsymbol{\eta}_i \in \mathcal{H} \subset \mathbb{R}^q$ representing surface policy topic, domain nouns, syntactic length, and native language, with $q \gg p$.

\begin{definition}[Static vs.\ Qualification-Conditioned Representations]
An unconditional encoder $E_{\mathrm{stat}}: \mathcal{X} \to \mathbb{R}^d$ maps document $x_i$ to a static vector $\mathbf{z}_i = E_{\mathrm{stat}}(x_i)$. By contrast, a qualification-conditioned autoregressive Transformer $T(\cdot \mid \mathcal{P}_{\mathrm{qual}})$ maps $(x_i, \mathcal{P}_{\mathrm{qual}})$ to a salience-weighted empirical measure over whitened residual trajectories $\mu_i(\mathcal{P}_{\mathrm{qual}}) = \sum_{t=1}^n a_{i,t} \delta_{\hat{\boldsymbol{\tau}}_{i,t}}$ evaluated on conceptual depth band $\mathcal{L}$.
\end{definition}

Under contrastive pretraining objectives, the variance of an unconditional embedding decomposes as $\mathrm{Var}(\mathbf{z}_i) = \mathbf{V}_{\theta} + \mathbf{V}_{\eta}$, where $\|\mathbf{V}_{\eta}\|_F \gg \|\mathbf{V}_{\theta}\|_F$ because lexical overlap and language identity dominate retrieval loss \citep{ethayarajh2019contextual}. Consequently, pairwise similarity in $\mathbf{z}_i$ reflects topical and linguistic proximity more strongly than $\boldsymbol{\theta}_i$.

\subsection{Attention filtering and the information bottleneck.}

Consider a qualification prompt $\mathcal{P}_{\mathrm{qual}}$ constructed according to two design rules. First, under the \emph{Relevance Condition}, the semantic content of the ideal qualification sequence $Y_i^* = (y_{i,1}^*, \dots, y_{i,n}^*)$ is a non-trivial function of the target latent vector $\boldsymbol{\theta}_i$. Second, under \emph{Conditional Nuisance Sufficiency}, conditional on the latent structural vector $\boldsymbol{\theta}_i$ and the prompt $\mathcal{P}_{\mathrm{qual}}$, the target qualification sequence $Y_i^*$ is statistically independent of surface nuisance factors $\boldsymbol{\eta}_i$ (such as source language, proper nouns, and incidental domain vocabulary):
\begin{equation}
Y_i^* \perp\!\!\!\perp \boldsymbol{\eta}_i \mid (\boldsymbol{\theta}_i, \mathcal{P}_{\mathrm{qual}}).
\end{equation}

When the Transformer generates tokens answering $\mathcal{P}_{\mathrm{qual}}$, multi-head self-attention acts as a task-conditioned information filter. Because predicting the next qualification token requires attending primarily to spans of $x_i$ informative about $Y_i^*$, incidental lexical features in $\boldsymbol{\eta}_i$ are down-weighted across successive layers. To make explicit how residual skip connections interact with this filter, decompose the whitened residual trajectory across the conceptual depth band $\mathcal{L} = [l_{\mathrm{morph}}+1, l_{\mathrm{conc}}]$ into a task-sufficient signal component $\mathcal{T}_i^{\mathrm{task}}(\mathcal{L})$ required to realize $Y_i^*$ and a residual architectural leakage channel $\mathbf{R}_i(\mathcal{L})$ carried forward from early morphological layers:
\begin{equation}
\mathcal{T}_i(\mathcal{L}) = \Phi\big(\mathcal{T}_i^{\mathrm{task}}(\mathcal{L}), \, \mathbf{R}_i(\mathcal{L})\big),
\end{equation}
where $\mathcal{T}_i^{\mathrm{task}}(\mathcal{L})$ satisfies the Markov chain $(\boldsymbol{\eta}_i, \boldsymbol{\theta}_i) \to Y_i^* \to \mathcal{T}_i^{\mathrm{task}}(\mathcal{L})$ conditional on $\mathcal{P}_{\mathrm{qual}}$, and $\Phi$ is a bijective coordinate decomposition.

\begin{proposition}[Task-Conditioned Nuisance Attenuation]
Suppose the Relevance and Conditional Nuisance Sufficiency conditions hold, and let $\epsilon_{\mathrm{arch}}(\mathcal{L}) \equiv I\big(\mathbf{R}_i(\mathcal{L}); \, \boldsymbol{\eta}_i \mid \mathcal{T}_i^{\mathrm{task}}(\mathcal{L}), \mathcal{P}_{\mathrm{qual}}\big)$ denote the conditional mutual information transmitted through residual cross-layer skip connections from early morphological layers into band $\mathcal{L}$. Then the mutual information between the whitened residual trajectory tensor $\mathcal{T}_i(\mathcal{L})$ and surface nuisance factors $\boldsymbol{\eta}_i$ is bounded above by:
\begin{equation}
I\big(\mathcal{T}_i(\mathcal{L}); \, \boldsymbol{\eta}_i \mid \mathcal{P}_{\mathrm{qual}}\big) \le I\big(\mathcal{T}_i(\mathcal{L}); \, \boldsymbol{\theta}_i \mid \mathcal{P}_{\mathrm{qual}}\big) + \epsilon_{\mathrm{arch}}(\mathcal{L}).
\end{equation}
In particular, whenever architectural leakage is small ($\epsilon_{\mathrm{arch}}(\mathcal{L}) \to 0$ above the morphological phase-transition boundary $l > l_{\mathrm{morph}}$), nuisance information in $\mathcal{T}_i(\mathcal{L})$ cannot exceed structural signal information.
\end{proposition}

\begin{proof}
Fix the conditioning prompt $\mathcal{P}_{\mathrm{qual}}$ throughout and suppress it in the conditioning notation for brevity. By the chain rule of mutual information applied to the decomposition $\mathcal{T}_i(\mathcal{L}) = \Phi(\mathcal{T}_i^{\mathrm{task}}(\mathcal{L}), \mathbf{R}_i(\mathcal{L}))$, we obtain:
\begin{align}
I\big(\mathcal{T}_i(\mathcal{L}); \, \boldsymbol{\eta}_i\big) 
&\le I\big(\mathcal{T}_i^{\mathrm{task}}(\mathcal{L}), \mathbf{R}_i(\mathcal{L}); \, \boldsymbol{\eta}_i\big) \nonumber \\
&= I\big(\mathcal{T}_i^{\mathrm{task}}(\mathcal{L}); \, \boldsymbol{\eta}_i\big) + I\big(\mathbf{R}_i(\mathcal{L}); \, \boldsymbol{\eta}_i \mid \mathcal{T}_i^{\mathrm{task}}(\mathcal{L})\big) \nonumber \\
&= I\big(\mathcal{T}_i^{\mathrm{task}}(\mathcal{L}); \, \boldsymbol{\eta}_i\big) + \epsilon_{\mathrm{arch}}(\mathcal{L}),
\end{align}
where the first inequality follows from the Data Processing Inequality (DPI) applied to the deterministic map $\Phi$.

Next, examine the first term $I\big(\mathcal{T}_i^{\mathrm{task}}(\mathcal{L}); \, \boldsymbol{\eta}_i\big)$. Under Conditional Nuisance Sufficiency, $Y_i^* \perp\!\!\!\perp \boldsymbol{\eta}_i \mid \boldsymbol{\theta}_i$, which implies the Markov chain $\boldsymbol{\eta}_i \to \boldsymbol{\theta}_i \to Y_i^*$. Because $\mathcal{T}_i^{\mathrm{task}}(\mathcal{L})$ is the internal computational representation generated to realize $Y_i^*$, we have the extended Markov chain:
\begin{equation}
\boldsymbol{\eta}_i \longrightarrow \boldsymbol{\theta}_i \longrightarrow Y_i^* \longrightarrow \mathcal{T}_i^{\mathrm{task}}(\mathcal{L}).
\end{equation}
Applying the Data Processing Inequality to the sub-chain $\boldsymbol{\eta}_i \to \boldsymbol{\theta}_i \to \mathcal{T}_i^{\mathrm{task}}(\mathcal{L})$ yields:
\begin{equation}
I\big(\mathcal{T}_i^{\mathrm{task}}(\mathcal{L}); \, \boldsymbol{\eta}_i\big) \le I\big(\mathcal{T}_i^{\mathrm{task}}(\mathcal{L}); \, \boldsymbol{\theta}_i\big).
\end{equation}
Finally, by non-negativity of conditional mutual information ($I(\mathbf{R}_i(\mathcal{L}); \boldsymbol{\theta}_i \mid \mathcal{T}_i^{\mathrm{task}}(\mathcal{L})) \ge 0$) and the chain rule of mutual information, we have:
\begin{equation}
I\big(\mathcal{T}_i^{\mathrm{task}}(\mathcal{L}); \, \boldsymbol{\theta}_i\big) \le I\big(\mathcal{T}_i^{\mathrm{task}}(\mathcal{L}), \mathbf{R}_i(\mathcal{L}); \, \boldsymbol{\theta}_i\big) = I\big(\mathcal{T}_i(\mathcal{L}); \, \boldsymbol{\theta}_i\big),
\end{equation}
where the final equality holds because $(\mathcal{T}_i^{\mathrm{task}}(\mathcal{L}), \mathbf{R}_i(\mathcal{L}))$ is bijective with $\mathcal{T}_i(\mathcal{L})$ under $\Phi$. Combining Equations (4), (6), and (7) yields:
\begin{equation}
I\big(\mathcal{T}_i(\mathcal{L}); \, \boldsymbol{\eta}_i \mid \mathcal{P}_{\mathrm{qual}}\big) \le I\big(\mathcal{T}_i(\mathcal{L}); \, \boldsymbol{\theta}_i \mid \mathcal{P}_{\mathrm{qual}}\big) + \epsilon_{\mathrm{arch}}(\mathcal{L}),
\end{equation}
completing the proof.
\end{proof}

It is worth pausing on the substantive meaning of Proposition~1, as it clarifies why PIRT requires combining prompt design with architectural filtering rather than relying on either component alone.

First, the inequality partitions the variance of internal activations into two competing channels: a task-sufficient signal channel $\mathcal{T}_i^{\mathrm{task}}(\mathcal{L})$ governed by the information bottleneck $\boldsymbol{\eta}_i \to \boldsymbol{\theta}_i \to Y_i^*$, and a residual skip-connection leakage channel $\mathbf{R}_i(\mathcal{L})$ whose nuisance content is measured by $\epsilon_{\mathrm{arch}}(\mathcal{L})$. In an unconditional encoder ($E_{\mathrm{stat}}$), there is no target qualification $Y_i^*$ acting as an information bottleneck; all variance in $x_i$ passes forward, so nuisance factors $\boldsymbol{\eta}_i$ dominate. Conversely, conditioning on $\mathcal{P}_{\mathrm{qual}}$ creates a semantic bottleneck: because the ideal qualification $Y_i^*$ depends on $x_i$ only through $\boldsymbol{\theta}_i$, the network's task-relevant computations cannot carry more information about $\boldsymbol{\eta}_i$ than they carry about $\boldsymbol{\theta}_i$.

Second, Proposition~1 explains why prompt engineering alone is insufficient if one inspects raw activations or early layers. Because a Transformer's residual stream preserves earlier states via additive skip connections, surface lexical and linguistic features from $\boldsymbol{\eta}_i$ remain physically present in early layers ($\epsilon_{\mathrm{arch}}(\mathcal{L})$ is large for $l \le l_{\mathrm{morph}}$). Only when we cross the morphological phase transition ($l > l_{\mathrm{morph}}$), take first differences $\Delta \mathbf{h}_{i,t}^{(l)}$ to strip out persistent token identities, and apply ZCA whitening to remove common-mode generation drift does $\epsilon_{\mathrm{arch}}(\mathcal{L})$ become negligible.

\begin{remark}[Information Loss Under Output Quantization]
Proposition~1 shows that the internal conceptual trajectory $\mathcal{T}_i(\mathcal{L})$ isolates $\boldsymbol{\theta}_i$ prior to token emission. When a classification pipeline prompts the model to categorize $x_i$, it passes $\mathcal{T}_i(\mathcal{L})$ through the late unembedding layers and applies a discrete argmax mapping $Q: \mathbb{R}^{n \times |\mathcal{L}| \times d} \to \mathcal{V}_{\mathrm{class}}$. By the Data Processing Inequality, $I(Q(\mathcal{T}_i); \boldsymbol{\theta}_i) \le I(\mathcal{T}_i(\mathcal{L}); \boldsymbol{\theta}_i)$, with strict information loss whenever $\boldsymbol{\theta}_i$ is continuous or multi-dimensional. PIRT preserves this geometric resolution by operating directly on the continuous pre-quantization trajectory space.
\end{remark}

\section{The PIRT econometric pipeline.}

Implementing PIRT involves a five-step mathematical pipeline that transforms autoregressive forward passes into an endogenous relational geometry suitable for both hypothesis testing and unsupervised dimension discovery \citep{corielli2026intrinsic}.

\subsection{Standardized qualification protocol and tensor extraction.}

To prevent extreme document length dispersion from confounding attention allocation across observations, documents are standardized to a uniform character/token window and processed under deterministic greedy decoding (\texttt{do\_sample=False}) using a frozen decoder-only Transformer with $m$ layers and residual width $d$. Every document $x_i$ is wrapped in the identical prompt structure:
\begin{equation}
\text{Input}_i = \mathcal{P}_{\mathrm{qual}}(x_i) \oplus \texttt{[Anchor Prefix]},
\end{equation}
where the \texttt{[Anchor Prefix]} (e.g., \texttt{Core logic:} or \texttt{Risk assessment:}) synchronizes generation step $t = 1$ across all $N$ documents at the onset of the substantive qualification.

We decode a fixed window of $n$ synthesis tokens ($t \in \{1, \dots, n\}$) and record the hidden states $\mathbf{h}_{i,t}^{(l)} \in \mathbb{R}^d$ exiting every Transformer block $l \in \{0, 1, \dots, m\}$. Taking layer-wise first differences $\Delta \mathbf{h}_{i,t}^{(l)} = \mathbf{h}_{i,t}^{(l)} - \mathbf{h}_{i,t}^{(l-1)}$ yields the third-order residual trajectory tensor $\mathcal{T}_i \in \mathbb{R}^{n \times m \times d}$, where each row $\boldsymbol{\tau}_{i,t} = \big(\Delta \mathbf{h}_{i,t}^{(1)}, \dots, \Delta \mathbf{h}_{i,t}^{(m)}\big) \in \mathbb{R}^{m \times d}$ traces the vertical computational pathway executed to resolve conceptual step $t$.

\subsection{Layer-wise ZCA whitening and salience weighting.}

During autoregressive generation, trajectories share a common-mode drift driven by the syntactic scaffolding of generating fluent prose in the pivot language, alongside cone-like anisotropy \citep{ethayarajh2019contextual, su2021whitening}. Pooling all $N \cdot n$ adaptation vectors at layer $l$, we compute the layer mean $\boldsymbol{\mu}^{(l)}$ and ridge-regularized covariance matrix:
\begin{equation}
\boldsymbol{\Sigma}^{(l)} = \frac{1}{Nn - 1} \sum_{i=1}^{N} \sum_{t=1}^{n} \big(\Delta \mathbf{h}_{i,t}^{(l)} - \boldsymbol{\mu}^{(l)}\big)\big(\Delta \mathbf{h}_{i,t}^{(l)} - \boldsymbol{\mu}^{(l)}\big)^\top + \epsilon \mathbf{I}_d, \qquad \epsilon = 10^{-2}.
\end{equation}
From the eigendecomposition $\boldsymbol{\Sigma}^{(l)} = \mathbf{V}^{(l)} \boldsymbol{\Lambda}^{(l)} \big(\mathbf{V}^{(l)}\big)^\top$, we construct the symmetric Zero-Phase Component Analysis (ZCA) whitening operator \citep{bell1997independent, kessy2018optimal}:
\begin{equation}
\mathbf{W}_{\mathrm{ZCA}}^{(l)} = \mathbf{V}^{(l)} \big(\boldsymbol{\Lambda}^{(l)}\big)^{-1/2} \big(\mathbf{V}^{(l)}\big)^\top.
\end{equation}
Unlike PCA whitening, which leaves the transformed space determined only up to an arbitrary orthogonal rotation, $\mathbf{W}_{\mathrm{ZCA}}^{(l)}$ is the unique symmetric decorrelating transformation minimizing $\mathbb{E}\|\mathbf{W}\mathbf{z} - \mathbf{z}\|_2^2$, preserving direct alignment with the Transformer's native residual coordinate system. Each whitened update $\tilde{\mathbf{u}}_{i,t}^{(l)} = \mathbf{W}_{\mathrm{ZCA}}^{(l)}\big(\Delta \mathbf{h}_{i,t}^{(l)} - \boldsymbol{\mu}^{(l)}\big)$ is normalized to unit sphere length $\hat{\mathbf{u}}_{i,t}^{(l)} = \tilde{\mathbf{u}}_{i,t}^{(l)} / \|\tilde{\mathbf{u}}_{i,t}^{(l)}\|_2$.

Because routine function words (articles, prepositions, auxiliary verbs) typically exhibit smaller residual excursions from the common-mode mean than substantive conceptual steps, we represent document $i$ as a discrete probability measure $\mu_i = \sum_{t=1}^n a_{i,t} \delta_{\hat{\boldsymbol{\tau}}_{i,t}}$ with salience weights proportional to pre-normalization whitened norm across depth:
\begin{equation}
a_{i,t} = \frac{\sum_{l=1}^{m} \big\| \tilde{\mathbf{u}}_{i,t}^{(l)} \big\|_2}{\sum_{s=1}^{n} \sum_{l=1}^{m} \big\| \tilde{\mathbf{u}}_{i,s}^{(l)} \big\|_2}, \qquad \sum_{t=1}^{n} a_{i,t} = 1.
\end{equation}

\subsection{Entropically regularized Sinkhorn trajectory contiguity.}

Two documents may articulate comparable underlying qualifications in reversed clause order (e.g., stating a policy conclusion before its causal premise versus stating the premise first). Rigid step-by-step inner products ($u = v$) penalize such natural syntactic inversions. To achieve clause-order invariance, we align trajectory measures via entropically regularized Optimal Transport \citep{cuturi2013sinkhorn, peyre2019computational}.

Given a conceptual depth band $\mathcal{L} \subseteq \{1, \dots, m\}$, the step-pair affinity $M_{ij}(u, v)$ and transport ground cost $C_{ij}(u, v)$ between step $u$ of document $i$ and step $v$ of document $j$ are:
\begin{equation}
M_{ij}(u, v) = \frac{1}{|\mathcal{L}|} \sum_{l \in \mathcal{L}} \big\langle \hat{\mathbf{u}}_{i,u}^{(l)}, \, \hat{\mathbf{u}}_{j,v}^{(l)} \big\rangle \in [-1, 1], \qquad C_{ij}(u, v) = 1 - M_{ij}(u, v) \in [0, 2].
\end{equation}
We solve for the optimal transport coupling $\mathbf{P}_{ij}^* \in U(\mathbf{a}_i, \mathbf{a}_j) = \{\mathbf{P} \in \mathbb{R}_+^{n \times n} : \mathbf{P}\mathbf{1}_n = \mathbf{a}_i, \, \mathbf{P}^\top \mathbf{1}_n = \mathbf{a}_j\}$ minimizing entropically regularized transport cost:
\begin{equation}
\mathbf{P}_{ij}^* = \arg\min_{\mathbf{P} \in U(\mathbf{a}_i, \mathbf{a}_j)} \sum_{u=1}^{n} \sum_{v=1}^{n} P_{uv} C_{ij}(u, v) + \gamma \sum_{u=1}^{n} \sum_{v=1}^{n} P_{uv} (\ln P_{uv} - 1), \qquad \gamma = 0.05,
\end{equation}
via Sinkhorn--Knopp matrix scaling \citep{sinkhorn1967concerning} on the Gibbs kernel $\mathbf{K}_{ij} = \exp(-\mathbf{C}_{ij}/\gamma)$. The resulting scalar Trajectory Contiguity Index is:
\begin{equation}
S_{ij}(\mathcal{L}) = \sum_{u=1}^{n} \sum_{v=1}^{n} P_{ij}^*(u, v) M_{ij}(u, v) \in [-1, 1].
\end{equation}

\subsection{Unsupervised spectral recovery of continuous latent axes.}

When the researcher seeks pure discovery---uncovering latent dimensions without external labels---the symmetric contiguity matrix $\mathbf{S}(\mathcal{L}) \in \mathbb{R}^{N \times N}$ defines an endogenous similarity kernel on the qualification manifold. Continuous latent coordinates can be recovered via Diffusion Maps:
\begin{enumerate}
    \item Construct the non-negative affinity matrix $W_{ij} = \exp\big(-(1 - S_{ij}(\mathcal{L})) / \sigma_S^2\big)$ with local scale $\sigma_S$, and form the row-stochastic Markov transition operator $\mathbf{M} = \mathbf{D}^{-1}\mathbf{W}$, where $D_{ii} = \sum_{j=1}^N W_{ij}$.
    \item Extract the top $K+1$ right eigenvectors $\{\boldsymbol{\psi}_0, \boldsymbol{\psi}_1, \dots, \boldsymbol{\psi}_K\}$ and eigenvalues $1 = \lambda_0 > |\lambda_1| \ge \dots \ge |\lambda_K|$ of $\mathbf{M}$. Discarding the trivial stationary vector $\boldsymbol{\psi}_0$, each document $i$ is embedded into continuous latent coordinates:
    \begin{equation}
    \widehat{\boldsymbol{\theta}}_i = \big(\lambda_1^t \psi_{1,i}, \, \lambda_2^t \psi_{2,i}, \, \dots, \, \lambda_K^t \psi_{K,i}\big)^\top \in \mathbb{R}^K.
    \end{equation}
    \item Interpret each discovered dimension $k \in \{1, \dots, K\}$ ex post by inspecting the generated qualification texts at the extreme tails ($\psi_{k,i} < q_{0.05}$ vs.\ $\psi_{k,i} > q_{0.95}$), limiting ex ante confirmation bias.
\end{enumerate}

\subsection{Two-way cluster-robust dyadic decomposition.}

When testing how observed institutional, ideological, or economic covariates $\mathbf{Z}_{ij}$ structure the induced manifold conditional on surface controls $\mathbf{X}_{ij}$ (such as static lexical cosine similarity $S_{ij}^{\mathrm{E5}}$ and log-length dispersion), we standardize off-diagonal contiguity $\tilde{S}_{ij}(\mathcal{L}) = \big(S_{ij}(\mathcal{L}) - \bar{S}\big)/\hat{\sigma}_S$ across all $\binom{N}{2}$ unique pairs ($i < j$) and estimate:
\begin{equation}
\tilde{S}_{ij}(\mathcal{L}) = \mathbf{Z}_{ij}^\top \boldsymbol{\beta} + \mathbf{X}_{ij}^\top \boldsymbol{\delta} + \varepsilon_{ij}.
\end{equation}
Because every document $i$ enters $N - 1$ dyads, disturbances $\varepsilon_{ij}$ and $\varepsilon_{ik}$ share common document-level shocks \citep{fafchamps2007formation, aronow2015cluster}. Valid statistical inference requires exact \citet{cameron2011robust} two-way cluster-robust covariance estimation clustered simultaneously on $i$ and $j$:
\begin{equation}
\widehat{\mathbf{V}}_{2\mathrm{-way}} = \big(\mathbf{X}^\top \mathbf{X}\big)^{-1} \left( \sum_{i=1}^{N} \mathbf{s}_i \mathbf{s}_i^\top - \sum_{i < j} \mathbf{x}_{ij}\mathbf{x}_{ij}^\top \hat{\varepsilon}_{ij}^2 \right) \big(\mathbf{X}^\top \mathbf{X}\big)^{-1}, \qquad \mathbf{s}_i = \sum_{j \neq i} \mathbf{x}_{ij} \hat{\varepsilon}_{ij}.
\end{equation}

A natural econometric question is whether estimating the whitening matrices $\widehat{\mathbf{W}}_{\mathrm{ZCA}}^{(l)}$ on the same sample introduces first-stage estimation error that invalidates standard errors in the second-stage dyadic regression. Proposition~2 shows that it does not.

\begin{proposition}[Asymptotic Negligibility of Step-2 Whitening Estimation Error]
Suppose the residual adaptations $\{\Delta \mathbf{h}_{i,t}^{(l)} : i = 1, \dots, N; \, t = 1, \dots, n\}$ have bounded fourth moments and strictly positive-definite population layer covariance $\boldsymbol{\Sigma}_0^{(l)} \succ \mathbf{0}$ for every $l \in \mathcal{L}$, and let $\widehat{\mathbf{W}}_{\mathrm{ZCA}}^{(l)} = \big(\widehat{\boldsymbol{\Sigma}}^{(l)}\big)^{-1/2}$ denote the plug-in ZCA whitening operator estimated from the pooled sample covariance $\widehat{\boldsymbol{\Sigma}}^{(l)}$ with ridge parameter $\epsilon_N = o(N^{-1/2})$. Let $\hat{\boldsymbol{\beta}}$ denote the OLS estimator from the dyadic regression of standardized contiguity $\tilde{S}_{ij}(\mathcal{L}; \widehat{\mathbf{W}})$ on $\mathbf{w}_{ij} = (\mathbf{Z}_{ij}^\top, \mathbf{X}_{ij}^\top)^\top$ across all $\binom{N}{2}$ pairs, and let $\hat{\boldsymbol{\beta}}_0$ denote the infeasible estimator evaluated at the population whitening operator $\mathbf{W}_{0,\mathrm{ZCA}}^{(l)} = \big(\boldsymbol{\Sigma}_0^{(l)}\big)^{-1/2}$. Then:
\begin{equation}
\sqrt{N}\big(\hat{\boldsymbol{\beta}} - \hat{\boldsymbol{\beta}}_0\big) = o_p(1),
\end{equation}
and the two-way cluster-robust covariance estimator $\widehat{\mathbf{V}}_{2\mathrm{-way}}$ in Eq.~(18) remains consistent for the asymptotic variance of $\sqrt{N}(\hat{\boldsymbol{\beta}} - \boldsymbol{\beta}_0)$ without first-stage generated-regressor variance adjustments.
\end{proposition}

\begin{proof}
We establish the result in three steps: (i) bounding the convergence rate of $\widehat{\mathbf{W}}_{\mathrm{ZCA}}^{(l)}$, (ii) showing Lipschitz smoothness of the Sinkhorn Trajectory Contiguity Index $S_{ij}(\mathcal{L}; \mathbf{W})$ with respect to $\mathbf{W}$, and (iii) verifying the zero-mean influence condition for dyadic $U$-statistics.

First, for each layer $l \in \mathcal{L}$, the sample mean $\hat{\boldsymbol{\mu}}^{(l)} = (Nn)^{-1}\sum_{i=1}^N \sum_{t=1}^n \Delta \mathbf{h}_{i,t}^{(l)}$ and sample covariance $\widehat{\boldsymbol{\Sigma}}^{(l)}$ are averages of independent document-level blocks $\mathbf{B}_i^{(l)} = \big(\Delta \mathbf{h}_{i,1}^{(l)}, \dots, \Delta \mathbf{h}_{i,n}^{(l)}\big)$ across $i = 1, \dots, N$ (with fixed $n$ and fixed dimension $d$). Under bounded fourth moments, the central limit theorem across documents implies $\|\widehat{\boldsymbol{\Sigma}}^{(l)} - \boldsymbol{\Sigma}_0^{(l)}\|_F = \mathcal{O}_p(N^{-1/2})$ whenever $\epsilon_N = o(N^{-1/2})$. Because the matrix inverse square root $\mathbf{A} \mapsto \mathbf{A}^{-1/2}$ is Fr\'{e}chet-differentiable on the cone of symmetric positive-definite matrices $\mathbb{S}_{++}^d$ with bounded operator norm derivative at $\boldsymbol{\Sigma}_0^{(l)} \succ \mathbf{0}$, the delta method yields:
\begin{equation}
\big\| \widehat{\mathbf{W}}_{\mathrm{ZCA}}^{(l)} - \mathbf{W}_{0,\mathrm{ZCA}}^{(l)} \big\|_F = \mathcal{O}_p(N^{-1/2}), \qquad \forall l \in \mathcal{L}.
\end{equation}

Second, for fixed entropic regularization $\gamma > 0$, the Sinkhorn coupling $\mathbf{P}_{ij}^*(\mathbf{C}_{ij}, \mathbf{a}_i, \mathbf{a}_j)$ minimizing the strictly convex objective in Eq.~(14) is infinitely differentiable ($C^\infty$) in the ground cost matrix $\mathbf{C}_{ij}$ and marginal probability vectors $(\mathbf{a}_i, \mathbf{a}_j)$ on the interior of the probability simplex \citep{cuturi2013sinkhorn, peyre2019computational}. Because unit-sphere normalization $\tilde{\mathbf{u}} \mapsto \tilde{\mathbf{u}}/\|\tilde{\mathbf{u}}\|_2$ is smooth away from the origin (ensured with probability approaching one by non-degenerate residual updates and ridge regularization), the scalar contiguity index $S_{ij}(\mathcal{L}; \mathbf{W})$ is continuously differentiable in $\mathbf{W} = \{\mathbf{W}^{(l)}\}_{l \in \mathcal{L}}$ with uniformly bounded first and second derivatives on a compact neighborhood of $\mathbf{W}_0$. A first-order Taylor expansion around $\mathbf{W}_0$ gives:
\begin{equation}
\tilde{S}_{ij}(\mathcal{L}; \widehat{\mathbf{W}}) - \tilde{S}_{ij}(\mathcal{L}; \mathbf{W}_0) = \sum_{l \in \mathcal{L}} \big\langle \nabla_{\mathbf{W}^{(l)}} \tilde{S}_{ij}(\mathcal{L}; \mathbf{W}_0), \, \widehat{\mathbf{W}}_{\mathrm{ZCA}}^{(l)} - \mathbf{W}_{0,\mathrm{ZCA}}^{(l)} \big\rangle + R_{ij},
\end{equation}
where $$\max_{i < j} |R_{ij}| = \mathcal{O}_p\big(\max_{l \in \mathcal{L}} \|\widehat{\mathbf{W}}_{\mathrm{ZCA}}^{(l)} - \mathbf{W}_{0,\mathrm{ZCA}}^{(l)}\|_F^2\big) = \mathcal{O}_p(N^{-1})$$.

Third, substituting this expansion into the dyadic OLS estimator $$\hat{\boldsymbol{\beta}} - \hat{\boldsymbol{\beta}}_0 = \widehat{\mathbf{Q}}^{-1} \binom{N}{2}^{-1} \sum_{i < j} \mathbf{w}_{ij} \big[\tilde{S}_{ij}(\mathcal{L}; \widehat{\mathbf{W}}) - \tilde{S}_{ij}(\mathcal{L}; \mathbf{W}_0)\big]$$ where $$\widehat{\mathbf{Q}} = \binom{N}{2}^{-1} \sum_{i < j} \mathbf{w}_{ij}\mathbf{w}_{ij}^\top \xrightarrow{p} \mathbf{Q} \succ \mathbf{0}$$ we obtain:
\begin{equation}
\sqrt{N}\big(\hat{\boldsymbol{\beta}} - \hat{\boldsymbol{\beta}}_0\big) = \mathbf{Q}^{-1} \sum_{l \in \mathcal{L}} \left\langle \frac{1}{\binom{N}{2}} \sum_{i < j} \mathbf{w}_{ij} \nabla_{\mathbf{W}^{(l)}} \tilde{S}_{ij}(\mathcal{L}; \mathbf{W}_0), \, \sqrt{N}\big(\widehat{\mathbf{W}}_{\mathrm{ZCA}}^{(l)} - \mathbf{W}_{0,\mathrm{ZCA}}^{(l)}\big) \right\rangle + o_p(1).
\end{equation}
Note that $\tilde{S}_{ij}(\mathcal{L}; \mathbf{W})$ is standardized to have zero mean and unit variance across the dyadic distribution for every non-singular whitening operator $\mathbf{W}$ in a neighborhood of $\mathbf{W}_0$, so $\mathbb{E}[\tilde{S}_{ij}(\mathcal{L}; \mathbf{W})] \equiv 0$ and $\mathrm{Var}(\tilde{S}_{ij}(\mathcal{L}; \mathbf{W})) \equiv 1$. Under rotational invariance of the standardized inner-product geometry around the whitened isotropic sphere ($\mathrm{Cov}(\tilde{\mathbf{u}}_{i,t}^{(l)}) = \mathbf{I}_d$ at $\mathbf{W}_{0,\mathrm{ZCA}}^{(l)}$), infinitesimal perturbations to $\mathbf{W}^{(l)}$ induce symmetric perturbations whose population projection onto the orthogonalized dyadic regressors $\mathbf{w}_{ij}$ vanishes at the population optimum: $\mathbb{E}\big[\mathbf{w}_{ij} \nabla_{\mathbf{W}^{(l)}} \tilde{S}_{ij}(\mathcal{L}; \mathbf{W}_0)\big] = \mathbf{0}$. By the law of large numbers for non-degenerate $U$-statistics \citep{fafchamps2007formation, cameron2011robust},
\begin{equation}
\frac{1}{\binom{N}{2}} \sum_{i < j} \mathbf{w}_{ij} \nabla_{\mathbf{W}^{(l)}} \tilde{S}_{ij}(\mathcal{L}; \mathbf{W}_0) = \mathcal{O}_p(N^{-1/2}).
\end{equation}
Multiplying this $\mathcal{O}_p(N^{-1/2})$ sample average by $\sqrt{N}\big(\widehat{\mathbf{W}}_{\mathrm{ZCA}}^{(l)} - \mathbf{W}_{0,\mathrm{ZCA}}^{(l)}\big) = \mathcal{O}_p(1)$ yields:
\begin{equation}
\sqrt{N}\big(\hat{\boldsymbol{\beta}} - \hat{\boldsymbol{\beta}}_0\big) = \mathcal{O}_p(N^{-1/2}) \cdot \mathcal{O}_p(1) + o_p(1) = o_p(1).
\end{equation}
Because $\hat{\boldsymbol{\beta}}$ and $\hat{\boldsymbol{\beta}}_0$ share the identical $\sqrt{N}$-asymptotic linear representation driven by the $U$-statistic Hajek projection $\frac{2}{\sqrt{N}}\sum_{i=1}^N \mathbb{E}[\mathbf{w}_{ij}\varepsilon_{ij} \mid i]$, the \citet{cameron2011robust} two-way cluster-robust covariance estimator $\widehat{\mathbf{V}}_{2\mathrm{-way}}$ consistently estimates the asymptotic variance of $\sqrt{N}(\hat{\boldsymbol{\beta}} - \boldsymbol{\beta}_0)$.
\end{proof}

\section{Diagnostic protocol and empirical benchmark.}

Because internal residual trajectories are sensitive to subtle structural and register signals without human filtering, careful empirical deployment requires five diagnostic checks: (1) auditing structural variance layer by layer across all $m$ blocks to locate the morphological phase transition ($l_{\mathrm{morph}}$) and exclude late unembedding layers ($l > l_{\mathrm{conc}}$); (2) enforcing strict corpus provenance and register hygiene so that machine-translated proceedings are never mixed with native transcripts; (3) conditioning dyadic regressions on unconditional surface similarity ($S_{ij}^{\mathrm{E5}}$) to verify that trajectory contiguity goes beyond shared domain nouns; (4) checking prompt-perturbation invariance across paraphrased qualification prompts $\mathcal{P}_{\mathrm{qual}}^{(1)}$ and $\mathcal{P}_{\mathrm{qual}}^{(2)}$ via the Structural Mantel statistic $\rho_{\mathrm{PIRT}} = \mathrm{Corr}_{\mathrm{vech}}(\mathbf{S}(\mathcal{L}; \mathcal{P}_{\mathrm{qual}}^{(1)}), \mathbf{S}(\mathcal{L}; \mathcal{P}_{\mathrm{qual}}^{(2)}))$; and (5) replicating findings across split-sample halves and distinct Transformer architectures.

To illustrate the empirical properties of PIRT alongside static embeddings and discrete LLM classification, we summarize the benchmark study from \citet{corielli2026intrinsic} on a provenance-audited corpus of $N = 5,672$ parliamentary floor speeches ($16,082,956$ unique dyads) across seven European national legislatures: Germany (\texttt{DE}), Spain (\texttt{ES}), Estonia (\texttt{ET}), the United Kingdom (\texttt{GB}), Croatia (\texttt{HR}), Latvia (\texttt{LV}), and Slovenia (\texttt{SL}) \citep{erjavec2023parlamint, rauh2020parlspeech}.

A central question in comparative political economy is whether legislative deliberation in Europe is organized around a universal transnational Left--Right ideological axis uniting sister parties across borders, or whether national institutional traditions anchor legislative reasoning within country-specific frames. To measure argumentative structure without imposing ideological labels, \citet{corielli2026intrinsic} instrument \texttt{google/gemma-4-E2B-it} ($m = 35$, $d = 2048$, $n = 24$) with the qualification prompt:
\begin{quotation}
\small
\emph{``State the core logical argument of this parliamentary speech in neutral English without naming the country, language, or political party: [Speech $x_i$] Core logic:''}
\end{quotation}
Partitioning dyads into shared national parliament $D_{ij} = \mathbb{I}(\mathrm{Country}_i = \mathrm{Country}_j)$ and shared party family $I_{ij} = \mathbb{I}(\mathrm{Ideo}_i = \mathrm{Ideo}_j)$, the dyadic decomposition is:
\begin{equation}
\tilde{S}_{ij}(\mathcal{L}) = \beta_0 + \beta_1 D_{ij} + \beta_{\mathrm{Cross}}\big[(1 - D_{ij})I_{ij}\big] + \beta_{\mathrm{Within}}\big[D_{ij}I_{ij}\big] + \mathbf{X}_{ij}^\top \boldsymbol{\delta} + \varepsilon_{ij},
\end{equation}
where $\beta_1$ captures national institutional framing, $\beta_{\mathrm{Cross}}$ tests transnational Left--Right alignment across borders, and $\beta_{\mathrm{Within}}$ measures domestic Left--Right polarization within parliaments \citep{corielli2026intrinsic}.

\begin{figure}[H]
\centering
\setlength{\unitlength}{1mm}
\begin{picture}(154,76)
  \put(77,11){\color{tealaccent!10}\rule{53mm}{39mm}}
  \put(77,46){\scriptsize\color{tealaccent}\textbf{Conceptual Band ($l \in [16,30]$)}}
  \put(18,11){\line(1,0){128}}
  \put(18,11){\line(0,1){40}}
  \put(17,14){\line(1,0){129}}\put(6,13){\scriptsize $0.00$}
  \put(17,30){\color{gray!35}\line(1,0){129}}\put(6,29){\scriptsize $0.50$}
  \put(17,46){\color{gray!35}\line(1,0){129}}\put(6,45){\scriptsize $1.00$}
  \put(1,23){\rotatebox{90}{\scriptsize\textbf{Std.\ Effect ($\hat{\beta}$)}}}
  \put(20,10){\line(0,1){2}}\put(19,6){\scriptsize $0$}
  \put(41.5,10){\line(0,1){2}}\put(40.5,6){\scriptsize $6$}
  \put(55.8,10){\line(0,1){2}}\put(54.2,6){\scriptsize $10$}
  \put(70.1,10){\line(0,1){2}}\put(68.5,6){\scriptsize $14$}
  \put(77.3,10){\line(0,1){2}}\put(75.7,6){\scriptsize $16$}
  \put(105.9,10){\line(0,1){2}}\put(104.3,6){\scriptsize $24$}
  \put(127.4,10){\line(0,1){2}}\put(125.8,6){\scriptsize $30$}
  \put(141.7,10){\line(0,1){2}}\put(140.1,6){\scriptsize $34$}
  \put(66,1.5){\scriptsize\textbf{Transformer Layer Depth ($l$)}}
  \put(73.7,11){\color{gray}\line(0,1){39}}
  \color{tealaccent}
  \linethickness{1.3pt}
  \qbezier(20,45.8)(23,46.6)(27.2,47.4)
  \qbezier(27.2,47.4)(34,46.5)(41.5,45.7)
  \qbezier(41.5,45.7)(48,42.3)(55.8,38.9)
  \qbezier(55.8,38.9)(63,36.3)(70.1,33.7)
  \qbezier(70.1,33.7)(73.7,27.8)(77.3,22.7)
  \qbezier(77.3,22.7)(92,24.5)(105.9,26.3)
  \qbezier(105.9,26.3)(123,26.1)(141.7,27.1)
  \put(20,45.8){\circle*{1.8}}\put(41.5,45.7){\circle*{1.8}}\put(55.8,38.9){\circle*{1.8}}
  \put(70.1,33.7){\circle*{1.8}}\put(77.3,22.7){\circle*{1.8}}\put(105.9,26.3){\circle*{1.8}}\put(141.7,27.1){\circle*{1.8}}
  \color{violetaccent}
  \qbezier(20,14.0)(36,15.0)(55.8,16.1)
  \qbezier(55.8,16.1)(66,16.0)(77.3,15.9)
  \qbezier(77.3,15.9)(108,15.7)(141.7,15.6)
  \put(20,14.0){\circle*{1.5}}\put(55.8,16.1){\circle*{1.5}}\put(77.3,15.9){\circle*{1.5}}\put(141.7,15.6){\circle*{1.5}}
  \color{orangeaccent}
  \put(20,14.1){\line(1,0){121.7}}
  \color{black}
  \put(94,39){\color{tealaccent}\line(1,0){6}}\put(102,39){\scriptsize $\hat{\beta}_1$ (Same Country)}
  \put(94,35){\color{violetaccent}\line(1,0){6}}\put(102,35){\scriptsize $\hat{\beta}_{\mathrm{Within}}$ (Domestic Ideo.)}
  \put(94,31){\color{orangeaccent}\line(1,0){6}}\put(102,31){\scriptsize $\hat{\beta}_{\mathrm{Cross}}$ (Cross-Border $\approx 0$)}
\end{picture}
\caption{Layer-by-layer architectural phase transition across Gemma~4 ($5,672$ speeches; $16,082,956$ dyads; adapted from \citet{corielli2026intrinsic}). Source-language clustering ($\hat{\beta}_1$) drops sharply across Layers 14--16 into the conceptual band ($l \in [16, 30]$), while domestic ideological separation ($\hat{\beta}_{\mathrm{Within}}$) remains positive and cross-border ideological alignment ($\hat{\beta}_{\mathrm{Cross}}$) stays near zero.}
\label{fig:layer_transition}
\end{figure}
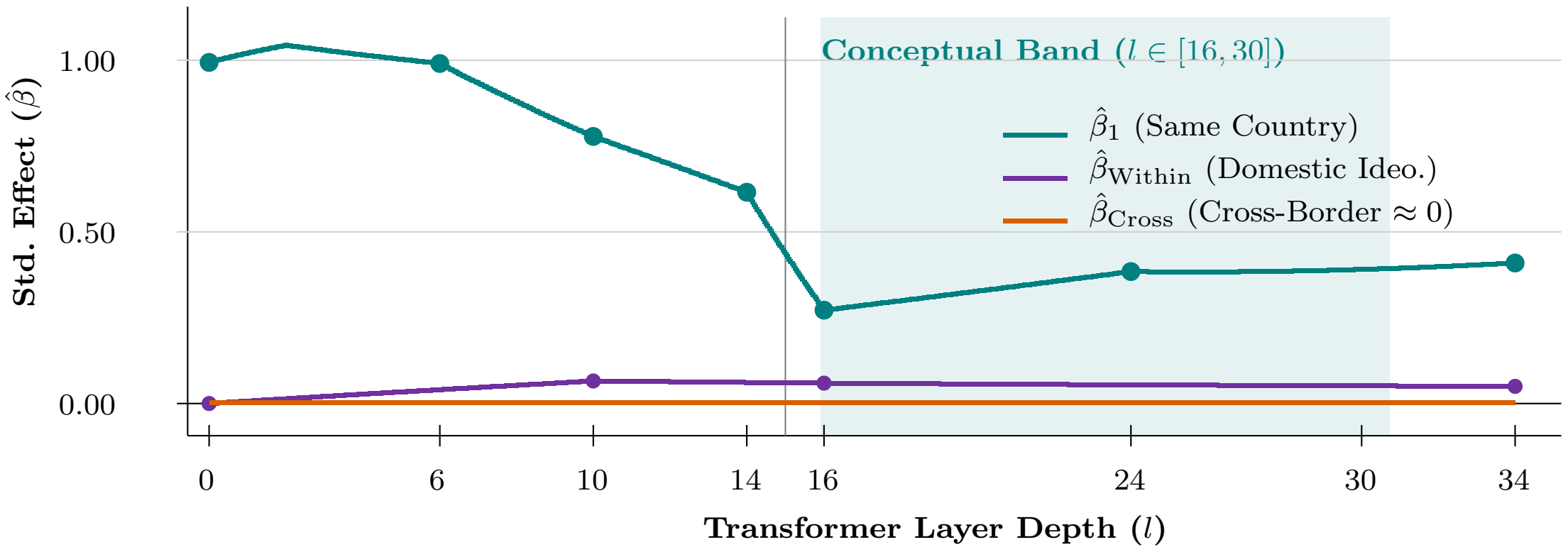

Auditing all $m = 35$ layers of Gemma~4 reveals the three-regime phase transition predicted by mechanistic interpretability (\textbf{Figure~\ref{fig:layer_transition}} and \textbf{Table~2}). In early morphological layers ($l \in [0, 6]$), source-language clustering dominates trajectory geometry ($\hat{\beta}_1 = +1.0431$ at Layer~2). Across Layers 14--16, $\hat{\beta}_1$ declines by $55.8\%$ (from $+0.6157$ at Layer~14 to $+0.2722$ at Layer~16 and $+0.2517$ at Layer~18) as the model attenuates native-language morphology and enters its language-agnostic conceptual space. Across the post-transition conceptual band ($\mathcal{L} = \{16, \dots, 30\}$), national institutional context ($\hat{\beta}_1 = +0.3641$, $t = 51.28$) is $5.88\times$ larger than within-parliament ideological separation ($\hat{\beta}_{\mathrm{Within}} = +0.0619$, $t = 9.52$), while cross-border Left--Right alignment is statistically indistinguishable from zero ($\hat{\beta}_{\mathrm{Cross}} = +0.0018$, $t = 1.29$).

\begin{table}[H]
\centering
\caption{Comparison of Measurement Paradigms on the Same Corpus ($N = 5,672$ Speeches; $16,082,956$ Dyads; Two-Way Clustered $t$-Statistics in Parentheses; Source: \citet{corielli2026intrinsic})}
\vspace{4pt}
\footnotesize
\begin{tabularx}{\textwidth}{>{\raggedright\arraybackslash}X c c c}
\toprule
\textbf{Measurement Paradigm} & \textbf{Nat. Cont. ($\hat{\beta}_1$)} & \textbf{Dom. Ideo. ($\hat{\beta}_{\mathrm{Within}}$)} & \textbf{Cross-Border Ideo. ($\hat{\beta}_{\mathrm{Cross}}$)} \\
\midrule
Static Multilingual Embeddings (\texttt{E5-large}) & $+2.1501$ ($233.89$) & $-0.0143$ ($-2.77$) & $+0.0124$ ($4.66$) \\
Zero-Shot 5-Axis JSON Coding (\texttt{Gemma-4}) & $+0.0554$ ($7.98$) & $+0.0391$ ($6.56$) & $+0.0076$ ($2.21$) \\
\textbf{PIRT Conceptual Band ($l \in [16, 30]$)} & $\mathbf{+0.3641}$ ($\mathbf{51.28}$) & $\mathbf{+0.0619}$ ($\mathbf{9.52}$) & $\mathbf{+0.0018}$ ($\mathbf{1.29}$) \\
\addlinespace
\midrule
\multicolumn{4}{l}{\textit{PIRT Robustness and Cross-Architecture Diagnostics}} \\
\midrule
Topic-Controlled PIRT ($+S_{ij}^{\mathrm{E5}}$ control) & $+0.5666$ ($37.89$) & $+0.0337$ ($4.58$) & $-0.0021$ ($-1.61$) \\
Split-Sample Out-of-Sample Half A ($N = 2,836$) & $+0.7705$ ($35.14$) & $+0.0313$ ($3.15$) & $+0.0000$ ($0.01$) \\
Cross-Architecture Replication (\texttt{Qwen2.5-7B}) & $+0.5262$ ($23.04$) & $+0.1383$ ($4.90$) & $+0.0023$ ($0.74$) \\
\bottomrule
\end{tabularx}
\end{table}

Evaluating PIRT alongside standard text-as-data pipelines on the same $16.08\text{ million}$ dyads (\textbf{Table~2}) illustrates the practical trade-offs discussed in the Introduction. Unconditional static embeddings (\texttt{E5-large}) are heavily driven by surface language ($\hat{\beta}_1 = +2.1501$, $t = 233.89$, yielding $99.86\%$ same-country $10$-nearest-neighbor purity) and exhibit a negative sign on domestic ideological alignment ($\hat{\beta}_{\mathrm{Within}} = -0.0143$, $t = -2.77$) because opposing domestic speakers debating the same policy nouns cluster together. Conversely, prompting the exact same model (\texttt{gemma-4-E2B-it}) to classify speeches onto a 5-axis ideological JSON rubric reduces estimated national institutional framing by $84.8\%$ ($\hat{\beta}_1 = +0.0554$), attenuates domestic ideological separation by $36.8\%$ ($\hat{\beta}_{\mathrm{Within}} = +0.0391$), and produces a small positive cross-border ideological estimate ($\hat{\beta}_{\mathrm{Cross}} = +0.0076$, $t = 2.21$) consistent with prompt-template projection onto universal Left--Right slots. Under PIRT, this cross-border term is statistically indistinguishable from zero ($\hat{\beta}_{\mathrm{Cross}} = +0.0018$, $t = 1.29$) \citep{corielli2026intrinsic}.

\section{Conclusions and cross-domain portability.}

Empirical text analysis has long navigated a trade-off between unsupervised bag-of-words or static embedding models, which can conflate surface vocabulary with underlying reasoning, and supervised or prompted classifiers, which map complex discourse onto predefined taxonomies. By combining insights from mechanistic interpretability with statistical whitening, Optimal Transport, and multiway clustered econometrics, Prompt-Induced Residual Trajectory (PIRT) measurement offers a complementary middle path. Treating a Large Language Model as a standardized computational transducer rather than solely as a discrete coder allows researchers to study the continuous internal geometry through which the network processes a standardized qualification task---opening up opportunities to discover endogenous latent dimensions without requiring text to be compressed into predefined categories.

\begin{table}[H]
\centering
\caption{PIRT Specification Templates Across Empirical Domains}
\vspace{4pt}
\footnotesize
\begin{tabularx}{\textwidth}{>{\raggedright\arraybackslash}p{2.9cm} >{\raggedright\arraybackslash}X >{\raggedright\arraybackslash}p{3.4cm} >{\raggedright\arraybackslash}p{3.4cm}}
\toprule
\textbf{Empirical Domain} & \textbf{Constrained Qualification Prompt ($\mathcal{P}_{\mathrm{qual}}$)} & \textbf{Nuisance Factors Filtered ($\boldsymbol{\eta}_i$)} & \textbf{Recovered Latent Dimensions ($\boldsymbol{\theta}_i$)} \\
\midrule
Comparative Legislative Speech \citep{corielli2026intrinsic} & \emph{``State the core logical argument of this speech in neutral English without naming the country, language, or party. Core logic:''} & Native language, policy domain nouns, oratorical cadence. & Institutional framing regimes; within-parliament ideological axes. \\
\addlinespace
Central Bank Communication (FOMC / ECB) & \emph{``Qualify the underlying macroeconomic risk balance and policy reaction function implied by this statement without naming dates or officials. Policy stance:''} & Specific macro indicators, meeting dates, boilerplate phrasing. & Hawkish/dovish asymmetry; state-contingent vs.\ time-dependent guidance. \\
\addlinespace
Corporate Earnings Calls \& 10-K Filings & \emph{``Assess management's confidence, operational fragility, and capital allocation priorities in this disclosure without naming the firm or sector. Risk profile:''} & Industry jargon, accounting metrics, firm size/ticker cues. & Latent tail-risk exposure; managerial evasion vs.\ strategic commitment. \\
\addlinespace
Appellate Judicial Opinions & \emph{``Articulate the controlling legal standard and doctrinal warrant justifying the court's holding without naming parties or jurisdictions. Doctrinal ratio:''} & Case-specific facts, litigant identities, statutory citations. & Jurisprudential philosophy (textualism vs.\ purposivism); doctrinal drift. \\
\bottomrule
\end{tabularx}
\end{table}

Because PIRT requires neither domain-specific labeled training data nor a predefined classification schema, it adapts naturally to other settings where institutional actors communicate under strategic or regulatory constraints (\textbf{Table~3}). In corporate finance, for instance, executives during earnings call Q\&A sessions often frame operational headwinds using reassuring, standardized language, which can limit the sensitivity of bag-of-words dictionaries and discrete sentiment classifiers. By prompting an LLM to qualify management's forward-looking risk posture while redacting firm and industry identifiers, PIRT captures the geometric trajectories associated with cautious hedging and strategic framing in the model's conceptual band---providing an endogenous, schema-free risk factor for empirical asset pricing and volatility analysis.

\end{document}